\documentclass[sigconf]{acmart}
\AtBeginDocument{%
  }

\copyrightyear{2026}
\acmYear{2026}
\setcopyright{cc}
\setcctype{by}
\acmConference[CHI EA '26]{Extended Abstracts of the 2026 CHI Conference on Human Factors in Computing Systems}{April 13--17, 2026}{Barcelona, Spain}
\acmBooktitle{Extended Abstracts of the 2026 CHI Conference on Human Factors in Computing Systems (CHI EA '26), April 13--17, 2026, Barcelona, Spain}
\acmDOI{10.1145/3772363.3799008}
\acmISBN{979-8-4007-2281-3/2026/04}

\usepackage{subcaption}
\usepackage{enumitem}
\begin{document}

\title{Skill Modulates Coaching Language in Embodied Motor Learning}

\author{Mariah Lynn Schrum}
\affiliation{%
  \institution{Toyota Research Institute}
  \city{Los Altos}
  \state{California}
  \country{USA}}
\email{mariah.schrum@tri.global}

\author{Srijan Srivatsa}
\affiliation{%
  \institution{Toyota Research Institute}
  \city{Los Altos}
  \state{California}
  \country{USA}}
\email{srijan.srivatsa@tri.global}

\author{Laporsha Dees}
\affiliation{%
  \institution{Toyota Research Institute}
  \city{Cambridge}
  \state{Massachusetts}
  \country{USA}}
\email{laporsha.dees.ctr@tri.global}

\author{Evelyn Dixon}
\affiliation{%
  \institution{Toyota Research Institute}
  \city{Los Altos}
  \state{California}
  \country{USA}}
\email{evelyn.dixon@tri.global}

\author{Patricio Reyes Gomez}
\affiliation{%
  \institution{Toyota Research Institute}
  \city{Cambridge}
  \state{Massachusetts}
  \country{USA}}
\email{patricio.reyesgomez.ctr@tri.global}

\author{Deepak Gopinath}
\affiliation{%
  \institution{Toyota Research Institute}
  \city{Cambridge}
  \state{Massachusetts}
  \country{USA}}
\email{deepak.gopinath@tri.global}

\author{Emily Sarah Sumner}
\affiliation{%
  \institution{Toyota Research Institute}
  \city{Cambridge}
  \state{Massachusetts}
  \country{USA}}
\email{emily.sumner@tri.global}

\author{Guy Rosman}
\affiliation{%
  \institution{Toyota Research Institute}
  \city{Cambridge}
  \state{Massachusetts}
  \country{USA}}
\email{guy.rosman@tri.global}

\author{Tiffany L. Chen}
\affiliation{%
  \institution{Toyota Research Institute}
  \city{Los Altos}
  \state{California}
  \country{USA}}
\email{tiffany.chen@tri.global}

\renewcommand{\shortauthors}{Schrum et al.}

\begin{abstract}
    Effective coaching requires instruction to be tailored to each student's skill level. While prior work has shown the importance of adaptive feedback, there is little quantitative evidence  showing how coaching language itself changes as a function of  skill level - particularly in real-time embodied domains. To address this gap, we collected a naturalistic dataset of an expert coach providing verbal instructions to students of varying skill  in a  high-performance driving simulation.  Using linguistic and interaction measures, we show that, as skill improves, coaching language shifts from concrete, instructional feedback, towards evaluative and affective language. At the same time, while overall feedback amount decreases,  language diversity increases, indicating a move toward denser, more expressive communication.   Together, these findings provide us with a better understanding of how a human coach modulates language as a function of learner skill and provide empirical grounding for the design of adaptive and personalized AI coaching systems.
    
\end{abstract}


\maketitle

\section{Introduction}

Recent advances in conversational AI have enabled the development of AI-based coaching systems capable of delivering verbal feedback in complex skill-learning domains, including sports and performance driving \cite{jiang2025designing,gopinath2025computational,goldi2025efficient}. Systems such as ApexTrainer \cite{costa2025dashboards} demonstrate the promise of conversational AI for interpreting performance data and providing actionable guidance to learners. However, these systems exhibit one key limitation: they struggle to adapt their feedback appropriately as a learner's skill evolves, reducing their perceived value for more experienced learners \cite{costa2025dashboards}.  


Prior work in sports coaching and  motor learning has shown the importance of adapting feedback as learners progress from novice to expert \cite{clancey1986intelligent}. For example, studies have examined the role of verbal feedback for supporting learning and motivation \cite{corbett2024systematic,mason2020sports,petancevski2022} and have shown that more advanced learners often require not only  different types of feedback but also different levels of instructional support \cite{kalyuga2003expertise,petancevski2022}.  However, much of this work relies on qualitative observations and outcome-level measures, providing limited quantitative insight into how coaching language  changes as a function of learner skill. In particular, there is a lack of empirical work characterizing how the amount, structure, and linguistic diversity of coaching language evolve across skill levels within a given task and coaching context. 

To support the development of skill-adaptive AI coaching systems, it is necessary to obtain quantitative, data-driven evidence about how human coaches  adjust their verbal feedback as learners become more advanced. Without these data-driven insights, AI coaches will have to rely on heuristics or ad hoc feedback strategies that may fail to align with the learner's needs.
 In this work, we address this gap by characterizing how human coaching language systematically varies as a function of learner skill in a high performance driving (HPD) domain, a compelling domain for studying coaching language because of the controlled and repeatable nature of the task. To enable this characterization, we collect a dataset of learners of diverse skill levels interacting with an experienced HPD coach. Specifically, we aim to understand how the \textit{type} of feedback,  the \textit{amount} of feedback, and the \textit{diversity} of feedback change as a function of skill. We further analyze how these metrics evolve over the course of a coaching session and provide insight into how this evolution is modulated by learner skill.  By quantitatively modeling these human-human interactions, our work provides the empirical grounding for the development of a data-driven AI coach that is capable of determining not only what to say but also \textit{how} to adapt its instructions as the learner's skill evolves.  


\section{Related Work}
We review prior work on skill-aware instruction, human coaching adaptation, and adaptive AI tutoring systems.

\textbf{Skill–Feedback Alignment in Embodied Instruction:}
Prior work across education, motor learning, and HCI shows that instructional feedback must be aligned with learner skill. When feedback is mismatched to expertise, it can increase cognitive load, hinder learning, and reduce motivation (i.e., the expertise reversal effect) \cite{kalyugaexpertise, sweller2011cognitive}. In embodied, time-critical motor domains such as high-performance driving, these effects are amplified: overly detailed feedback can disrupt performance for advanced learners by diverting attention from task-relevant cues, while insufficient guidance for novices can lead to confusion and breakdowns in shared understanding \cite{Salmoni1984KnowledgeOR,sherwood1988knowledge,wulf2007attention,hinds1999curse,clark1999}.

\textbf{Skill-Dependent Adaptation in Human Coaching:}
Research in coaching and motor learning suggests that instructors adapt both the type and amount of feedback as learners gain experience. Novices tend to receive frequent, directive feedback, whereas more skilled learners receive less frequent, more evaluative and abstract feedback that supports autonomy and refinement \cite{mason2020sports,petancevski2022}. Qualitative studies further suggest shifts in terminology and framing as learners acquire domain knowledge \cite{Abraham01021998,cushion2012}. However, this literature largely relies on qualitative analyses or outcome-level measures, offering limited quantitative insight into how coaching language itself—such as feedback volume, functional role, or linguistic diversity—systematically varies with learner skill within a shared task and coaching context.

\textbf{Adaptive Instruction in Education and AI Tutoring Systems:}
Intelligent tutoring systems and AI-supported learning environments have explored adaptive feedback based on learner knowledge and performance \cite{woolf2010building,vanlehn2011relative,alevenhelp,schrum2023reciprocal_mind_meld}, with recent extensions to motor learning and shared autonomy–based coaching \cite{srivastava2022assistive,srivastava2025proximal,hou2023teachingbot}. Across these systems, adaptation typically occurs at the level of task selection, curriculum structure, or control authority. Language, when present, is often treated as fixed or templated rather than as an adaptive channel. Consequently, comparatively little work has examined how the \emph{language} of an AI coach should adapt with learner skill—particularly in embodied motor domains where feedback form, density, and abstraction are critical.

\section{Study Design and Data Collection}
We conducted a  simulator study to collect a dataset of real-time coaching instructions delivered to participants of diverse HPD skill levels. The study protocol was reviewed and approved by WCG IRB  \#20232162.

\textbf{Participants:} We collected data from a total of 23 participants spanning novice to advanced-intermediate skill. We recruited novice participants through a professional recruiting firm and recruited more experienced HPD drivers via word-of-mouth. 
The average age was 35.4 (SD: 8.7) and 47.83\% were female.  52.2\% identified as White, 26.1\% as African American, 17.4\% as Hispanic/Latino, and 4.4\% as Asian. 

Coaching was provided by a professional instructor with over a decade of performance driving experience and more than six years of coaching experience, including both on-track  and simulator-based training. The coach was prompted to provide real-time feedback as they normally would in a coaching session to encourage naturalistic interactions.

After observing the participant drive a lap around the track, the coach was prompted to rate the participant's skill level from 1-100, anchored with standard HPD skill designations \cite{hpdelevels} (novice, intermediate, intermediate 2, and advanced). 
100 corresponded to the level of a professional F1 driver.
78.3\% were rated between 1 and 30 (novice), 17.4\% between 31 and 50 (intermediate 1), and 4.4\% between 51 and 60 (intermediate 2). No participants were rated above 60.  We note that these are subjective ratings by the coach which differ from the skill scores described in Section \ref{sec:metrics}.

\textbf{Simulator Setup:} We collected data in a static driving simulator - a modality that is commonly used for coaching in HPD due to its accessibility and safety. The simulator was built on the CARLA physics engine adapted for racing on the Thunderhill West and East tracks in Willows, CA. Vehicle telemetry, control inputs, and audio were recorded using ROS, enabling synchronized capture of driving behavior and verbal coaching. The student and coach each had their own audio channels to support downstream analysis of coaching instructions.

\begin{figure*}[t]
  \centering
  \includegraphics[width=\textwidth]{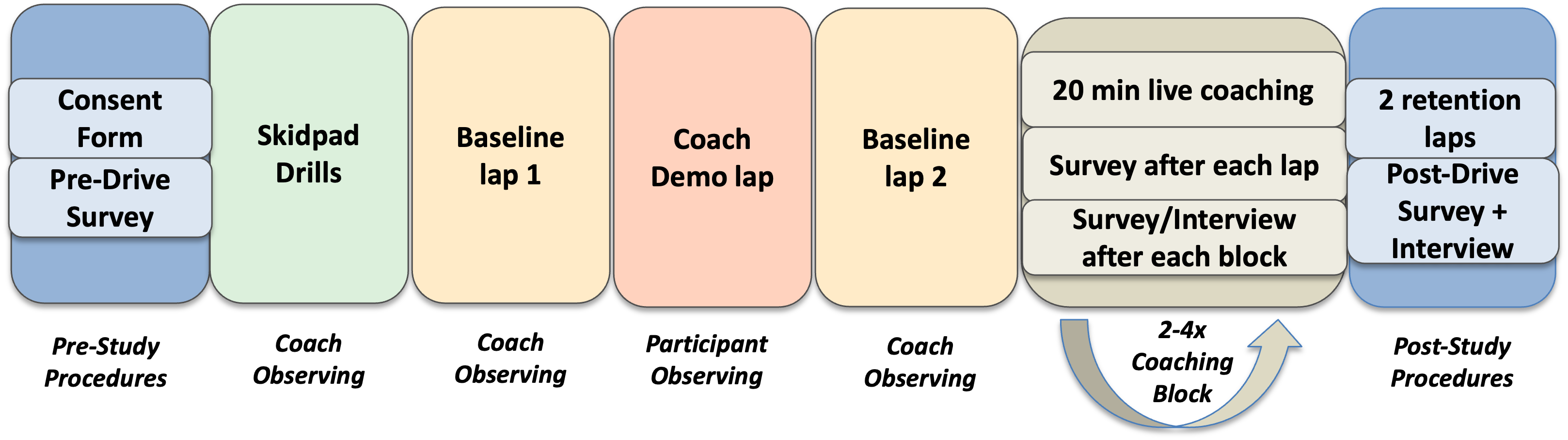}
  \caption{ Study protocol flow highlighting pre-study logistical procedures (blue), coach observation of baseline laps and drills (yellow, green), coach demonstration (red), repeated coaching block (grey), and post-study procedures (blue).}
  \Description{
A horizontal flow diagram illustrating the study procedure. 
The diagram is divided into color-coded blocks representing phases of the study: pre-study procedures, baseline driving and drills, coach demonstration, repeated coaching blocks, and post-study procedures. 
The sequence begins with consent and demographic surveys, followed by skidpad drills and baseline laps without instruction. 
Next, the coach drives a demonstration lap. 
Participants then complete repeated 20-minute coaching blocks during which they drive while receiving real-time verbal feedback. 
Each block concludes with surveys and skill ratings. 
The study ends with two retention laps without coaching.
}
  \label{fig:protocol3}
\end{figure*}

\textbf{Procedure:} Figure~\ref{fig:protocol3} shows an overview of the study. Each participant was assigned one of four tracks (Thunderhill East or West, clockwise or counterclockwise) and drove on this track for the entirety of the study. At the beginning of the study, participants  filled out a consent form outlining the study procedure and any potential risks (e.g., motion sickness), followed by a demographics survey.  Next they completed skidpad drills and  a baseline lap in which they drove around the track without receiving any instructions or feedback from the coach. The data from the skidpad drills and baseline lap  are  used in our analysis to gain an unbiased estimate of student skill before coaching begins. 
Next, the participant was introduced to  the coach and the coach drove a demonstration lap, explaining the basics of HPD. Lastly, the participant completed one more baseline lap without any instruction from the coach. 

The rest of the study proceeded in 20-minute blocks. In each block the participant drove laps around the track while the coach provided verbal instructions both during the lap (concurrent feedback) and in between each lap (between-lap feedback).   At the end of 20 minutes  the coach and participant completed surveys. The participant answered questions related to motion sickness and workload and the coach rated the participant's current skill level. Lastly, the participant completed two retention laps in which no coaching instructions were provided. Participants completed on average  three blocks, totaling approximately 60 minutes of coaching per participant.

\section{Quantifying Coaching Language and Skill}
\label{sec:metrics}
To analyze how coaching language varies with learner skill, we  extract language data from each session and estimate each participant’s skill level. Below, we describe how language is extracted from audio recordings and processed for analysis. We then outline our approach for estimating learner skill and describe the linguistic metrics used in our analyses.

\noindent\textbf{Language Extraction:} Audio recordings from the coach were time-synchronized with vehicle telemetry, allowing us to segment coaching audio by lap start and end times. This resulted in one coaching audio file per lap. Each audio segment was transcribed using OpenAI Whisper, producing a text transcript of the coach’s  instructions for each lap. 

\begin{figure*}[t]
  \centering

  \begin{subfigure}[t]{0.2\linewidth}
    \centering
    \includegraphics[width=\linewidth]{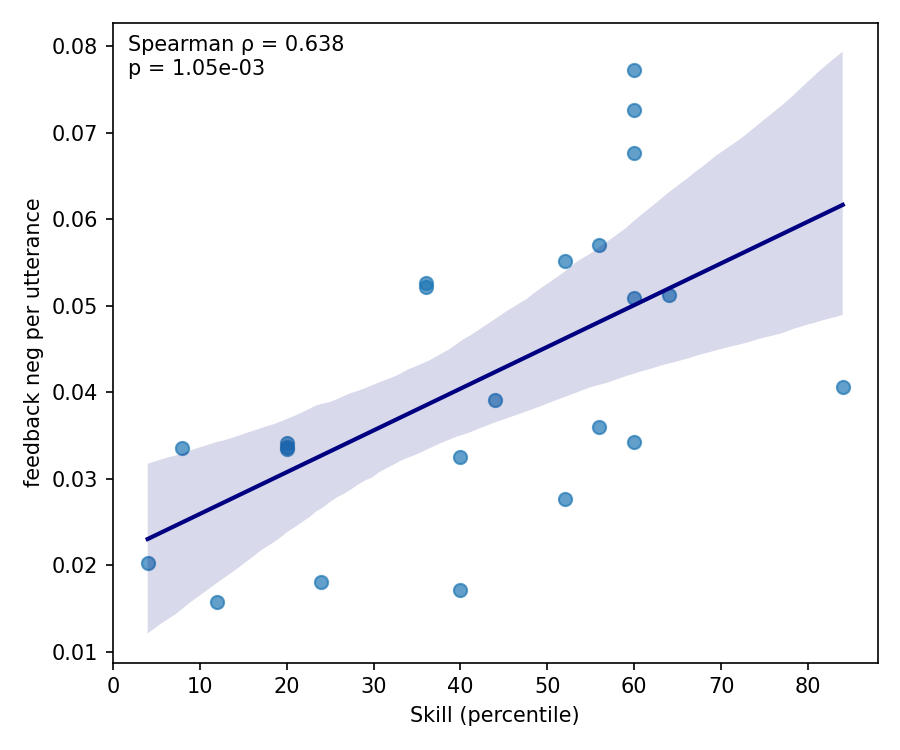}
    \caption{Negative feedback}
    \label{fig:neg_skill}
  \end{subfigure}\hfill
  \begin{subfigure}[t]{0.2\linewidth}
    \centering
    \includegraphics[width=\linewidth]{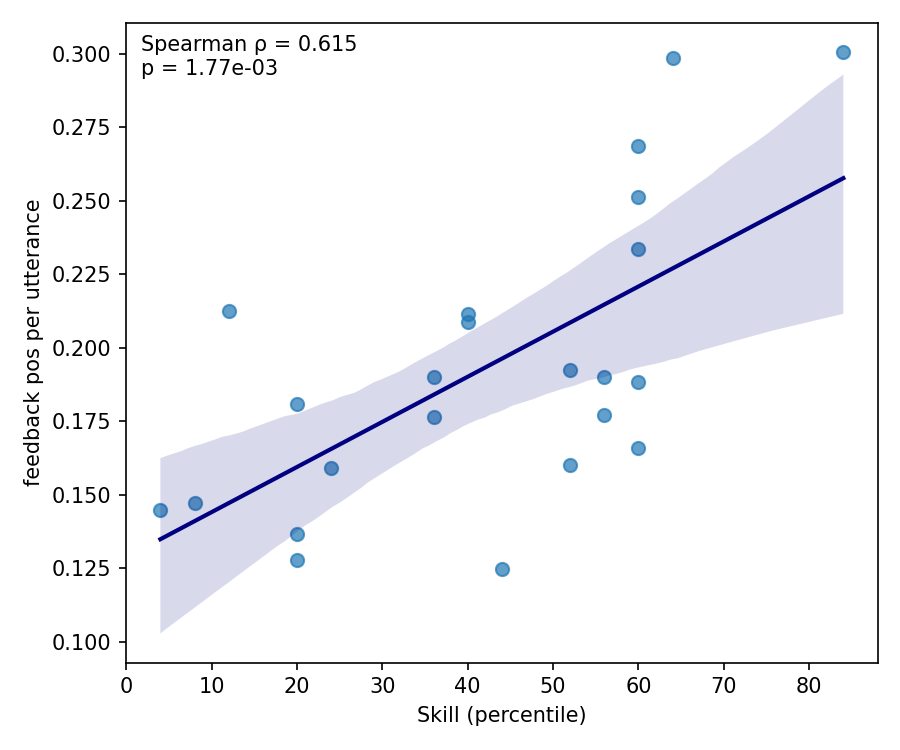}
    \caption{Positive feedback}
    \label{fig:pos_skill}
  \end{subfigure}\hfill
  \begin{subfigure}[t]{0.2\linewidth}
    \centering
    \includegraphics[width=\linewidth]{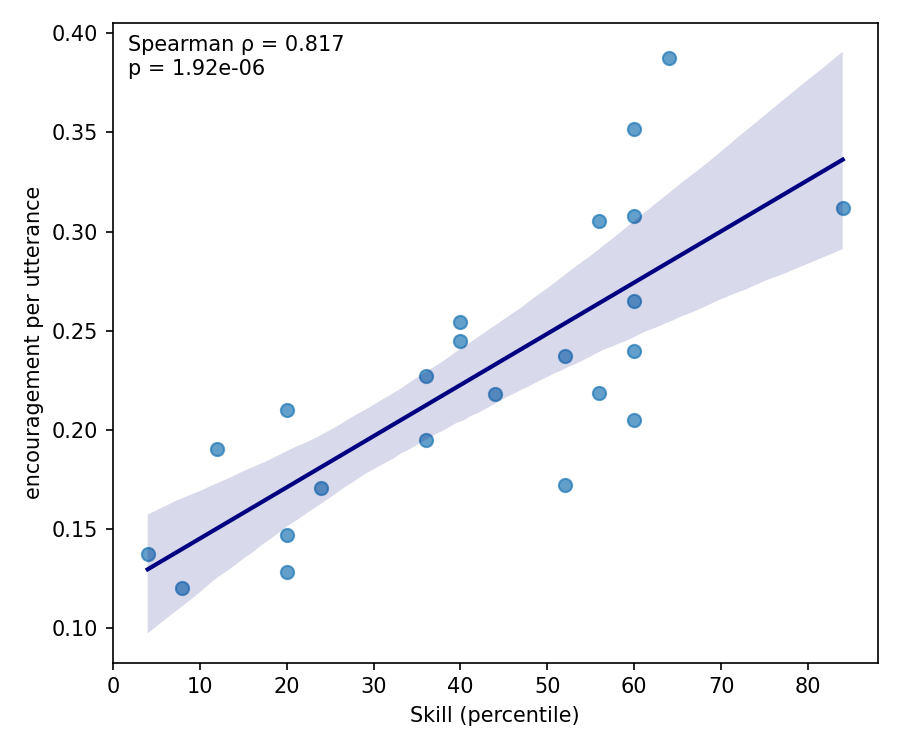}
    \caption{Encouragement}
    \label{fig:enc_skill}
  \end{subfigure}\hfill
  \begin{subfigure}[t]{0.2\linewidth}
    \centering
    \includegraphics[width=\linewidth]{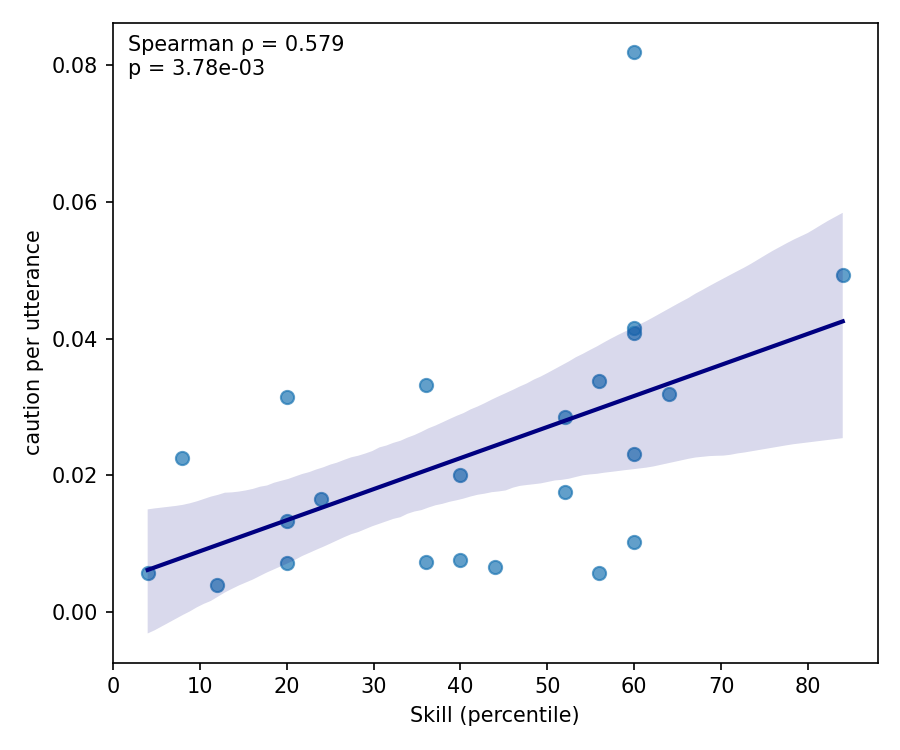}
    \caption{Cautionary feedback}
    \label{fig:caution_skill}
  \end{subfigure}

  \vspace{0.25em}

  \begin{subfigure}[t]{0.2\linewidth}
    \centering
    \includegraphics[width=\linewidth]{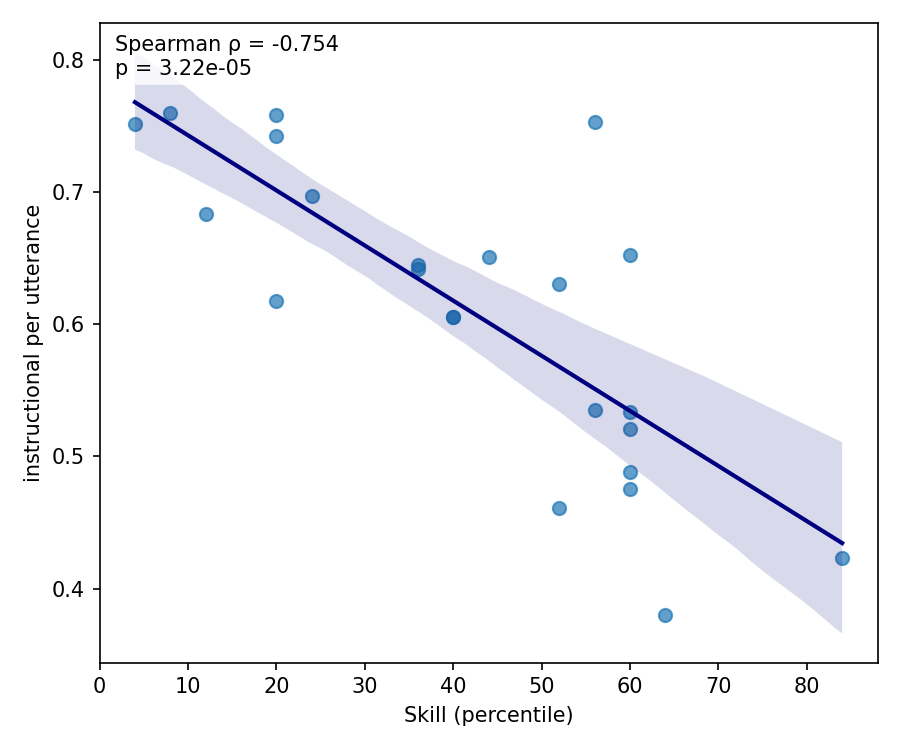}
    \caption{Instructional feedback}
    \label{fig:instr_skill}
  \end{subfigure}\hfill
  \begin{subfigure}[t]{0.2\linewidth}
    \centering
    \includegraphics[width=\linewidth]{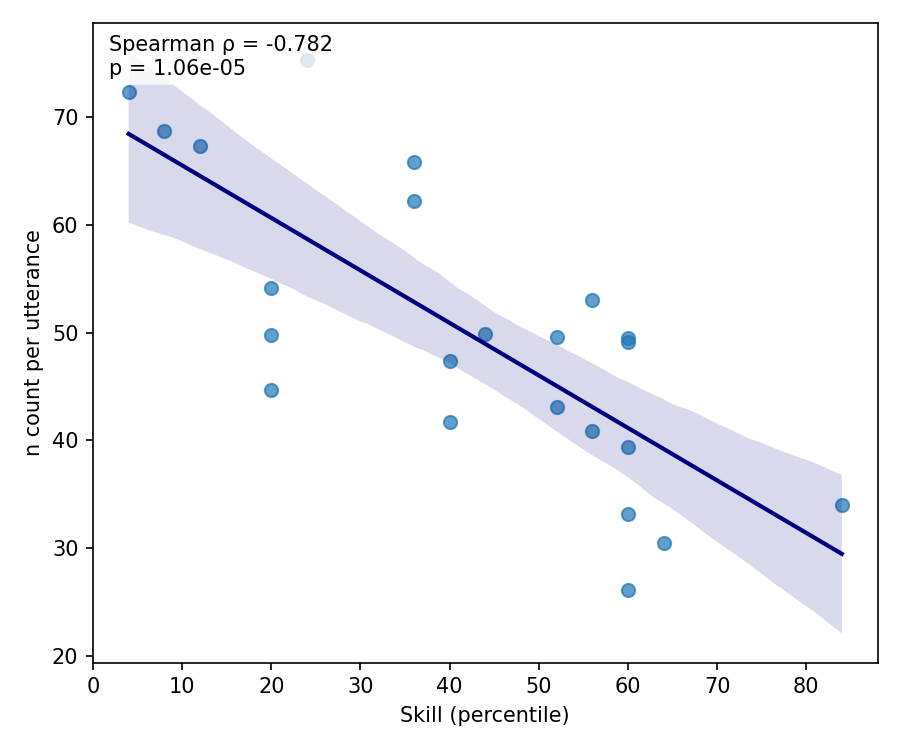}
    \caption{Feedback amount}
    \label{fig:volume_skill}
  \end{subfigure}\hfill
  \begin{subfigure}[t]{0.2\linewidth}
    \centering
    \includegraphics[width=\linewidth]{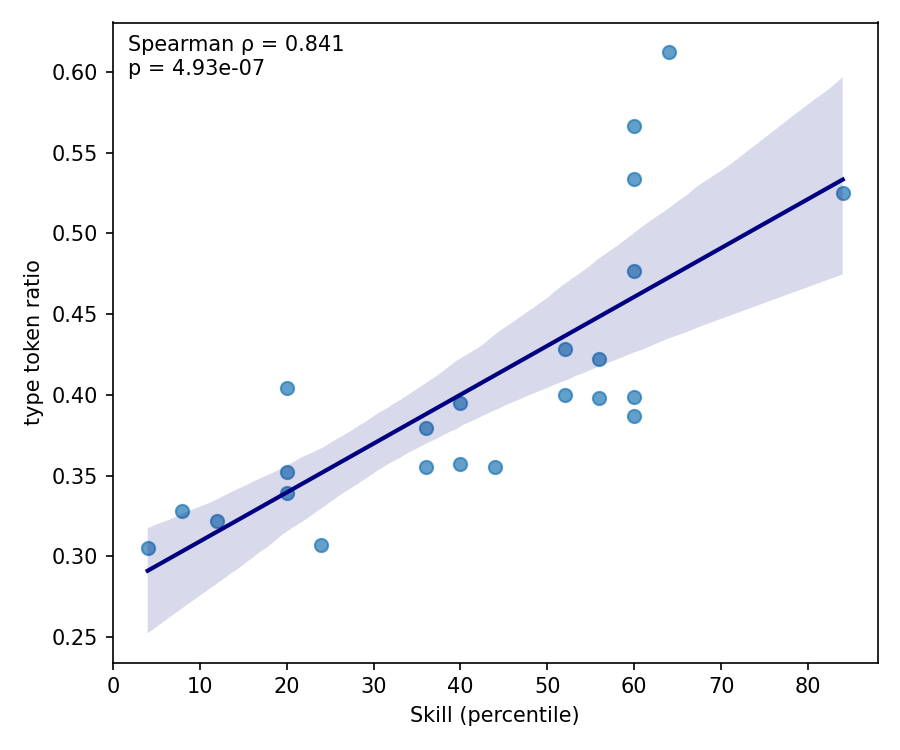}
    \caption{Language diversity}
    \label{fig:diversity_skill}
  \end{subfigure}\hfill
  \begin{subfigure}[t]{0.2\linewidth}
    \centering
    \includegraphics[width=\linewidth]{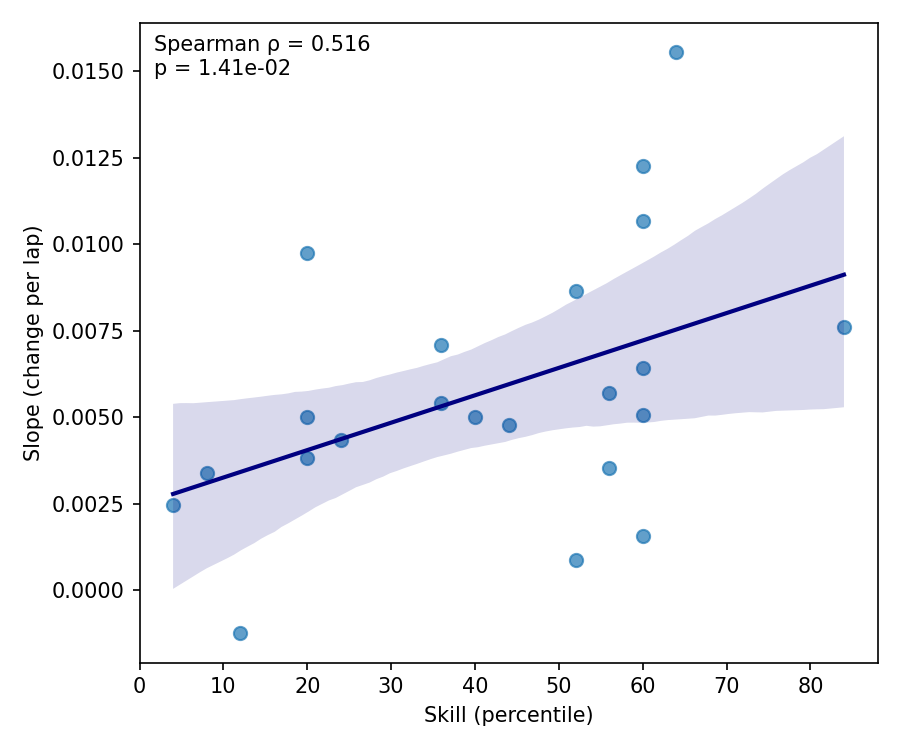}
    \caption{Diversity change}
    \label{fig:diversity_skill_slope}
  \end{subfigure}

  \caption{
  Relationships between data-driven estimates of learner skill and coaching language characteristics.
  Top row: evaluative feedback (positive and negative) and affective feedback (encouragement and caution).
  Bottom row: instructional feedback, feedback amount, and language diversity.
  }
  \Description{
Eight scatter plots arranged in two rows of four panels. 
Each plot shows learner skill percentile on the horizontal axis and a coaching language metric on the vertical axis. 
The top row displays proportions of negative feedback, positive feedback, encouragement, and cautionary feedback. 
The bottom row displays instructional feedback proportion, total number of utterances per lap, type–token ratio, and change in type–token ratio over time. 
Instructional feedback and total feedback amount decrease as skill increases, while both positive and negative evaluative feedback increase with skill. 
Encouragement and cautionary feedback also increase with skill. 
Language diversity, measured by type–token ratio, increases with skill, and the rate of increase in diversity over time is greater for more skilled drivers.
}
  \label{fig:skill_language_overview}
\end{figure*}

Recent work has shown that large language models (LLMs) can reliably support categorization of   utterances in interaction settings \cite{wang2023promptbased,huang2025promptbasedllm}. Inspired by this prior work, we used an LLM (LLaMA 3.1) \cite{metallama2024llama3} to assist with categorizing utterances based on their instructional function. We ran the model locally using the Ollama framework and prompted it with the following: \textit{"You are annotating utterances from a high-performance driving coach.
Each input is a SINGLE utterance from the coach, spoken during or between laps on a race track.
The utterance may belong to multiple categories (e.g., both instructional and encouragement)"}. Feedback categories were chosen to reflect functionally distinct roles of coaching language identified in prior work on motor learning and coaching (e.g., action guidance, performance evaluation, and attentional or motivational regulation) \cite{mason2020sports,petancevski2022}. 
The following description of each category was provided to LLaMA.

\begin{description}[leftmargin=1.5em,
                    topsep=0pt,
                    itemsep=0pt,
                    parsep=0pt,
                    partopsep=0pt]
\item[\texttt{is\_instructional} (bool):]
True if the utterance is primarily giving driving instructions or commands about what to do with the car, line, gaze, etc.
Examples: ``brake later here'', ``look to the apex'', ``turn in earlier''.

\item[\texttt{is\_feedback\_positive} (bool):]
True if the utterance contains positive feedback related to actions (e.g., ``good line'').

\item[\texttt{is\_feedback\_negative} (bool):]
True if the utterance contains negative or corrective feedback; it can be gentle (e.g., ``too early on throttle'').

\item[\texttt{is\_caution} (bool):]
True if the utterance warns, asks to be careful, or regulates risk (e.g., ``take it easy'').

\item[\texttt{is\_encouragement} (bool):]
True if the utterance is motivational or encouraging (e.g., ``you got this''). While the categories overlap,  \texttt{is\_encouragement} supports motivation or confidence, whereas \texttt{is\_feedback\_positive} explicitly evaluates prior driving behavior.
\end{description}

 To verify the fidelity of the labels provided by LLaMA, we had two independent reviewers (following the same prompts provided to LLaMA) label 100 samples. We found that LLaMA’s labels closely matched those of human annotators (91.9\% label accuracy, micro-F1 = 0.73) and achieved agreement comparable to human–human consistency (92.3\%), suggesting that the model performs within the range of  human inter-annotator variability.

\noindent\textbf{Skill Estimation: }To study how language differs based on skill level, we require an expressive, robust, and scalable estimate of learner skill —one that can be computed autonomously from behavioral data and therefore supports real-time adaptation in AI coaching systems. Because participants drove on one of four different tracks to improve generalization, lap time alone was not a reliable proxy for overall skill. Moreover, discrete skill labels or coach-assigned ratings are costly to obtain, subject to rater bias, and difficult to scale across participants or contexts. 

Instead, we estimate participant skill using the data-driven approach described in \cite{Schrum2025}, which produces a continuous vector representation of driver skill based on driving trajectories, control inputs, and vehicle telemetry data. The skidpad drills and initial baseline laps were used to compute this skill representation. We then applied dimensionality reduction to the resulting skill vectors and converted each participant’s representation into a percentile score, yielding a reproducible estimate of overall skill that is well suited for large-scale analysis.

To validate this data-driven skill estimate, we compared it to the coach’s independent assessments and found a strong positive correlation (Spearman’s $\rho = 0.754, p < 0.001)$, indicating substantial agreement between the two. We nonetheless rely on the data-driven skill estimate in our analysis as coach ratings may be biased and influenced by limited exposure to the participant. 

\noindent\textbf{Language Metrics:} We analyzed coaching language using three primary metrics: \textit{feedback type}, \textit{feedback amount}, and \textit{language diversity}. Feedback type captures the functional role of each utterance, distinguishing between \textit{instructional} feedback that provides actionable guidance for future behavior, \textit{evaluative} feedback that reflects on prior performance (positive or negative), and \textit{affective} feedback that regulates motivation, attention, or risk (e.g., encouragement and caution). Feedback amount was measured as the total number of utterances per lap. Language diversity was quantified using the \textit{type–token ratio}, defined as the ratio of unique words to total words within a lap-level transcript.


\section{Results}
In the following section, we conduct correlation analyses to investigate how language changes with initial learner skill. We use Spearman’s rank-order correlation ($\rho$) for all  analyses. To account for differences in driving speed and lap duration, all count-based language metrics are normalized by the total number of utterances per lap. Normalized metrics are then averaged across laps for each driver. We focus our analysis only on \textit{concurrent} feedback - i.e., feedback provided by the coach during lap driving. We leave the analysis of between-lap feedback to future work. 

\noindent\textbf{Feedback Type Varies with Learner Skill:} 
As skill increases, coaching shifts from action prescription to performance evaluation.
Novice drivers, who have limited intuition about which actions to take and when, primarily receive concrete instructional feedback with the most novice learners receiving nearly double the percentage of instructional feedback compared to the most experienced learner (Fig. \ref{fig:instr_skill}; $\rho=-.75$, $p<.001$). 
This pattern reflects a coaching strategy focused on direct action guidance rather than performance evaluation or risk management.

As learners become more skilled, the coach increasingly shifts away from prescriptive instruction toward evaluating the quality of the learner’s actions. Specifically, we find that more skilled drivers receive significantly more \textit{evaluative} feedback—utterances that comment on performance rather than prescribing what to do next. As shown in Figs. \ref{fig:neg_skill} and \ref{fig:pos_skill}, this pattern is reflected in strong positive correlations between skill and both negative ($\rho=.63$, $p=.001$) and positive ($\rho=.61$, $p=.002$) feedback , suggesting that coaches expect experienced drivers to already know what actions to take and instead use language to refine execution.

In addition to this shift toward evaluation, more skilled drivers also receive significantly more \textit{affective} feedback compared to novices. 
As shown in Figs. \ref{fig:enc_skill} and \ref{fig:caution_skill}, both encouragement and cautionary feedback increase with skill ($\rho=.77$, $p<.001$; $\rho=.56$, $p=.005$), suggesting that as learners become more proficient, coaching language increasingly focuses on maintaining optimal engagement and managing risk.

\noindent\textbf{Feedback Amount Decreases with Increasing Skill:} Not only does the type of feedback vary with skill, but the amount of feedback also has a strong relationship with skill. As shown in Fig. \ref{fig:volume_skill}, novices tend to receive more feedback overall compared to more advanced drivers ($\rho=-.78$, $p<.001$), with the most novice driver receiving nearly twice as much feedback as the most experienced driver. This pattern suggests that coaches actively regulate how frequently they intervene, providing denser guidance for novices while allowing advanced drivers greater autonomy. This finding is in keeping with prior work in the expert reversal effect which suggests that additional feedback may be harmful to experts by increasing cognitive load rather than supporting performance \cite{kalyuga2003expertise}.

\noindent\textbf{Language Diversity Reflects Skill-Dependent Coaching Strategies:} Despite providing less feedback overall to experienced drivers, as shown in Fig. \ref{fig:diversity_skill}, the diversity of the language that the coach uses increases significantly with skill ($\rho=.84$, $p<.001$), suggesting that the coach may be communicating information in a more compact, expressive way. 
This pattern may also reflect the coach’s use of more diverse language to convey increasingly complex concepts to advanced drivers, or the emergence of a richer shared language between experienced drivers and the coach, in which shorthand, domain-specific terminology, and varied expressions can be used effectively.

\noindent\textbf{Skill Modulates How Coaching Language Evolves Over Time:} In addition to summary metrics, we aim to analyze how skill may inform the evolution of these metrics through repeated interactions. To do this, we compute a line of best fit for a given metrics over the set of laps in which the participant interacts with the coach and investigate if this rate of change correlates with skill. We do not observe skill-dependent differences in how feedback types change over time, likely reflecting the relatively short interaction window (<2 hours). In contrast, we find that language diversity continues to diverge over time, increasing more rapidly for skilled drivers ($\rho=.51$, $p=.014$) as shown in Figure \ref{fig:diversity_skill_slope}. This suggests that while high-level coaching strategies may stabilize quickly, the shared language between coach and skilled learner continues to evolve, becoming richer and more expressive with repeated interaction.

\section{Conclusion and Design Implications}
 
Our results demonstrate that adapting verbal feedback based on learner skill is critical for enabling an AI coach to effectively mirror the way a human coach interacts with learners of diverse skill levels. 
Specifically, AI coaches should be capable of shifting their feedback from concrete, instructional guidance toward richer, more evaluative language as learner skill increases. Whereas novices benefit from frequent, explicit instructions, more experienced learners appear to expect more diverse feedback that supports performance refinement rather than step-by-step direction. 

In practice, this suggests that an AI driving coach should dynamically regulate both feedback density and linguistic form based on an inferred skill estimate. For example, a novice might receive directive prompts such as “brake now” or “turn in earlier,” while a higher-skilled driver might instead hear, “you committed early to the apex on that last turn.” Beyond feedback frequency, the coach should also adjust abstraction and language diversity, selecting more expressive or domain-specific phrasing as shared expertise develops.

By quantitatively characterizing how human coaching language varies with skill, our work provides empirical guidance for designing AI systems that adapt not only the content of feedback, but also its timing, density, and linguistic structure in embodied, time-critical domains.

\section{Limitations}
Our study is limited by the fact that data was collected from a single coach. While this allowed us to control for individual coaching style, future work should examine whether these patterns generalize across multiple coaches. Importantly, the computational pipeline used here (automatic transcription, LLM-assisted functional labeling, and telemetry-based skill estimation) is fully scalable and can be applied to larger multi-coach and multi-domain datasets.

Additionally, our investigation focused on the domain of HPD. Although this domain provides a useful testbed for studying embodied, time-critical coaching, other motor domains may produce different language–skill relationships. Extending this analysis to additional embodied tasks will be an important direction for future work. Finally, the relatively short duration of each coaching interaction may limit conclusions about longer-term adaptation or learning effects.

\bibliographystyle{ACM-Reference-Format}
\bibliography{references}
\end{document}